\documentclass[10pt,twocolumn,letterpaper]{article}

\usepackage{cvpr}              

\usepackage{times}
\usepackage{epsfig}
\usepackage{graphicx}
\usepackage{amsmath}
\usepackage{amssymb}

\definecolor{cvprblue}{rgb}{0.21,0.49,0.74}
\usepackage[pagebackref,breaklinks,colorlinks,allcolors=cvprblue]{hyperref}

\def\paperID{17} 
\def\confName{CVPR}
\def\confYear{2025}

\definecolor{grayhighlight}{RGB}{213,229,255}

\newsavebox\CBox
\def\textBF#1{\sbox\CBox{#1}\resizebox{\wd\CBox}{\ht\CBox}{\textbf{#1}}}

\begin{document}
	
	\title{Real-Time Video Super-Resolution on Smartphone GPUs: \\ Mobile AI 2026 Challenge Report}
	
	\author{
		Andrey Ignatov \and Georgy Perevozchikov \and Radu Timofte 
		\and Kailing Tang \and Liwen Zhang \and Zhe Xu \and Zhipei Lei \and Minjian Zhang \and Dingyong Gou \and Yanlin Wu \and Cong Li \and Xiaohui Cui
		\and Diankai Zhang \and Biao Wu \and Shaoli Liu \and Si Gao \and Chengjian Zheng \and Ning Wang
		\and Siyue Teng \and Yuxuan Jiang \and Fan Zhang \and David Bull
	}
	
	\maketitle

	\begin{abstract}
		
		Video super-resolution is a popular computer vision problem with a wide range of applications on mobile devices driven by the rapid proliferation of video communication and streaming services. This creates a need for efficient deep learning-based models that are not only performant but can also be deployed on constrained mobile hardware. In this Mobile AI challenge, we address this problem and propose the participants to design fast solutions that can perform real-time video upsampling to HD resolution while running on popular mobile GPUs from Qualcomm and Arm. For this, the participants were provided with the REDS dataset and trained models to do an efficient 4X video upscaling. The runtime of all models was evaluated on the Snapdragon 8 Elite Gen 5 and Dimensity 9500 chipsets with the Adreno and Mali GPUs, respectively. Top solutions proposed in this challenge are able to perform high-quality video upsampling at up to 60 FPS on both platforms while reaching a PSNR score of over 28 dB. A comprehensive description of the models developed in the challenge is provided in this paper.
		
	\end{abstract}
	{\let\thefootnote\relax\footnotetext{%
			\hspace{-5mm}$^*$Andrey Ignatov, Georgy Perevozchikov and Radu Timofte are the organizers of the Mobile AI 2026 challenge \textit{(andrey@vision.ee.ethz.ch, georgii.perevozchikov@uni-wuerzburg.de, radu.timofte@uni-wuerzburg. de)}. The other authors participated in the challenge. \\ Appendix \ref{sec:apd:team} contains the authors' team names and affiliations.\\ \\ Mobile AI 2026 Workshop website: \\ \url{https://ai-benchmark.com/workshops/mai/2026/}
	}}
	
	\section{Introduction}
	
	\begin{figure*}[t!]
		\centering
		\setlength{\tabcolsep}{1pt}
		\resizebox{\linewidth}{!}
		{
			\begin{tabular}{ccccc}
				\includegraphics[width=0.3\linewidth]{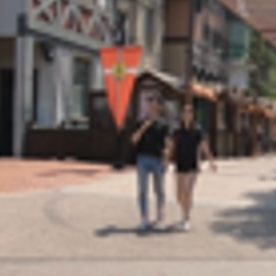}&
				\includegraphics[width=0.3\linewidth]{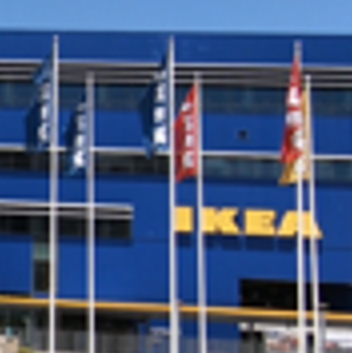}&
				\includegraphics[width=0.3\linewidth]{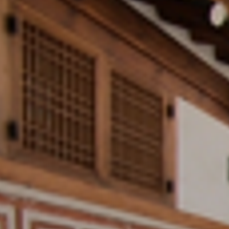}&
				\includegraphics[width=0.3\linewidth]{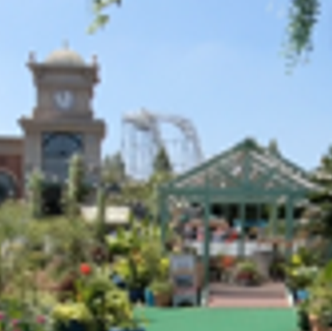}&
				\includegraphics[width=0.3\linewidth]{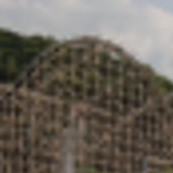}\\
				\includegraphics[width=0.3\linewidth]{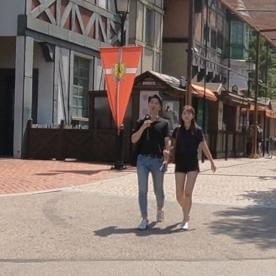}&
				\includegraphics[width=0.3\linewidth]{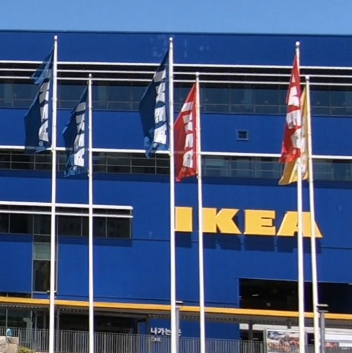}&
				\includegraphics[width=0.3\linewidth]{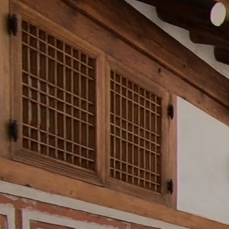}&
				\includegraphics[width=0.3\linewidth]{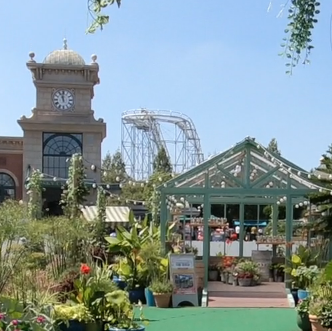}&
				\includegraphics[width=0.3\linewidth]{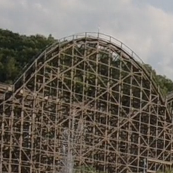}\\
			\end{tabular}
		}
		\vspace{0cm}
		\caption{Sample crops from the original video frames (top row) and the target high-resolution frames (bottom row).}
		\label{fig:qualitative}
		\vspace{-0.2cm}
	\end{figure*}

	In contrast to single-image super-resolution, which relies solely on the intrinsic characteristics of an individual image for upscaling, video super-resolution introduces an extra challenge by requiring the aggregation of information across multiple highly correlated yet spatially misaligned frames within a video sequence. An increased widespread of video streaming services, along with smartphones becoming the primary medium for content consumption, have created a strong need for efficient and mobile-friendly video super-resolution approaches. Over the past years, many accurate deep learning-based solutions have been proposed for this problem~\cite{shi2016real,kappeler2016video,sajjadi2018frame,nah2019ntire,nah2019ntire2,wang2019edvr,fuoli2019efficient,liu2022video,chan2022basicvsr++,zhou2024upscale,jain2025ntire}. However, a primary limitation of these approaches is that they are typically focused on optimizing the restoration quality, while neglecting the computational efficiency required for mobile platforms, where resource constraints are a critical consideration. In this challenge, we directly address this problem and propose the participants to design efficient video super-resolution models that can run on recent smartphone GPUs.
	
	Designing deep learning models that run efficiently on mobile devices~--- especially across different AI accelerators like NPUs~--- is a complex challenge. It demands careful analysis of hardware constraints such as limited operator support, restricted memory capacity and bandwidth, reduced accuracy for quantized models and specific driver behavior of NPUs. Even when certain layers or operations are technically supported, they may be executed inefficiently due to constraints related to NPU hardware architecture or its driver implementation, and thus create performance bottlenecks during inference. A striking example here would be the Google Tensor NPU present in all recent Google Pixel smartphones that, despite having quite high theoretical peak performance, is unable to efficiently accelerate the vast majority of even simplistic CNN-based models~\cite{ignatov2025MAISR}. As a result, achieving low latency and energy efficiency often requires partial or complete redesigns of model architectures. For a more detailed discussion of these challenges and the performance of modern mobile AI accelerators we refer to~\cite{ignatov2019ai,ignatov2018ai}. Overall, all these limitations require various adaptations of the standard deep learning models for their efficient deployment on mobile NPUs, including conventional optimizations like 16-bit / 8-bit~\cite{chiang2020deploying,jain2019trained,jacob2018quantization,yang2019quantization,li2021mqbench,nagel2021white,bondarenko2021understanding,siddegowda2022neural,tan2024mobilequant,lin2025awq} and low-bit~\cite{cai2020zeroq,uhlich2019mixed,banner2019post,ignatov2020controlling,liu2018bi,zhuo2022empirical,bhalgat2020lsq+,kim2023memory,dettmers2023case,bondarenko2024low,li2025memory} quantization, network pruning and compression~\cite{chiang2020deploying,li2019learning,
		liu2019metapruning,obukhov2020t,kim2021pqk,hawks2021ps,zheng2022model,xu2023sparsebytenn,kuzmin2023pruning,wang2024towards}, NPU-specific adaptations, platform-aware neural architecture search~\cite{howard2019searching,tan2019mnasnet,wu2019fbnet,
		wan2020fbnetv2,mills2021profiling,chu2021discovering,zhan2021achieving,wu2022compiler,chitty2022neural,yoshihama2023hardware}, \etc.
	
	In this Mobile AI Challenge, the participants were proposed to develop efficient deep learning super-resolution models that can upscale videos to HD resolution directly on smartphone GPUs. The participating teams were provided with the original high-quality and downscaled by a factor of 4 videos from the REDS~\cite{nah2019ntire} dataset to train their networks. The runtime of the models was evaluated on mobile GPUs present in the Snapdragon 8 Elite Gen 5 and the Dimensity 9500 chipsets. Each submission was evaluated based on both image fidelity and runtime efficiency, thus balancing reconstruction quality with model efficiency. All solutions developed during this challenge are fully compatible with the LiteRT~\cite{LiteRT2025} (former TensorFlow Lite) framework, enabling deployment on a variety of Linux and Android-based IoT platforms, smartphones, and edge devices.
	
	\smallskip
	
	
	This challenge is a part of the \textit{MAI 2026 Workshop and Challenges} consisting of the following competitions:
	
	
	
	\begin{itemize}
		\item 4K Image Super-Resolution on Mobile NPUs~\cite{ignatov2025sr4k}
		\item Real-Time Video Super-Resolution on Smartphone GPUs
		\item Efficient Image Denoising on Smartphone GPUs~\cite{ignatov20254denoising}
		\item RGB Photo Enhancement on Smartphone GPUs~\cite{ignatov2025rgb}
		\item Learned Smartphone ISP on Mobile GPUs~\cite{ignatov2025isp}
		\item Bokeh Effect Rendering on Smartphone GPUs~\cite{ignatov2025bokeh}
		\item Efficient LLMs for On-Device Deployment
		\item Adapting Stable Diffusion for Efficient On-Device Inference
	\end{itemize}
	
	\normalsize
	
	
	\noindent The results and solutions obtained in the previous \textit{Mobile AI Challenges} are described in the following papers:
	
	
	\begin{itemize}
		\item Image Super-Resolution on Mobile NPUs~\cite{ignatov2021real,ignatov2022efficient,ignatov2025MAISR}
		\item Learned ISP on Mobile NPUs and GPUs~\cite{ignatov2021learned,ignatov2022learned,ignatov2025MAIRAW}
		\item Video Super-Resolution on Mobile GPUs~\cite{romero2021real,ignatov2022power}
		\item Image Denoising on Mobile GPUs~\cite{ignatov2021fastDenoising}
		\item Bokeh Effect Rendering on Mobile GPUs~\cite{ignatov2022realistic}
		\item Camera Scene Detection on Smartphones~\cite{ignatov2021fastSceneDetection,pouget2021fast}
		\item RGB Photo Enhancement on Mobile GPUs~\cite{ignatov2025MAIRGB}
		\item Depth Estimation on Mobile Devices~\cite{ignatov2021fastDepth,ignatov2022efficient}
	\end{itemize}
	
	\normalsize
	
	\begin{figure*}[t!]
		\centering
		\setlength{\tabcolsep}{1pt}
		\resizebox{0.96\linewidth}{!}
		{
			\includegraphics[width=1.0\linewidth]{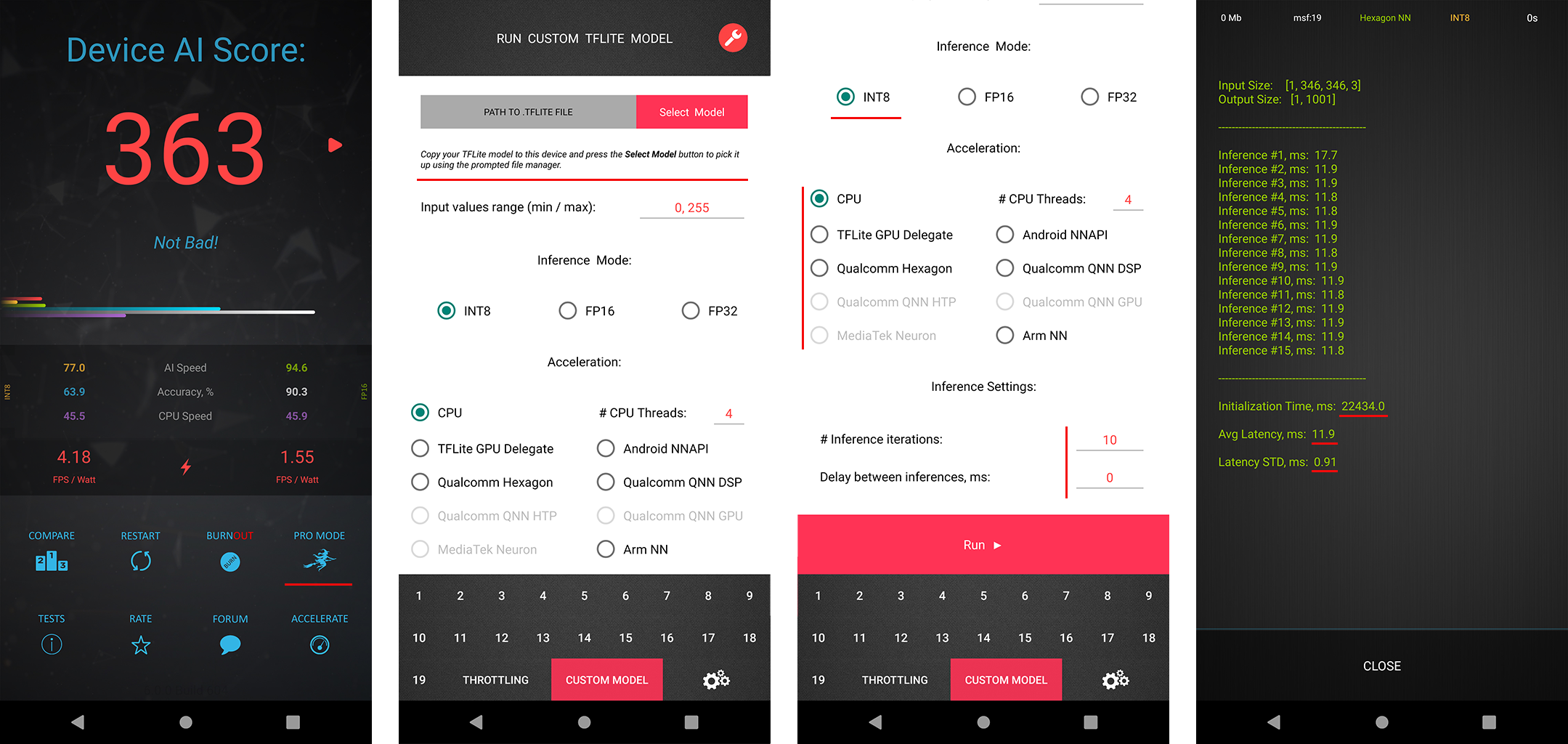}
		}
		\vspace{0.2cm}
		\caption{Loading and running custom TensorFlow Lite models with AI Benchmark application. The currently supported acceleration options include Qualcomm QNN, Hexagon NN, MediaTek Neuron, TFLite GPU, Android NNAPI and ARM NN delegates as well as CPU inference (LiteRT / XNNPACK backends). The latest app version can be downloaded at \url{https://ai-benchmark.com/download}}
		\label{fig:ai_benchmark_custom}
	\end{figure*}

	\section{Challenge}
	
	To design an efficient and practical solution for mobile-related tasks, the following key components are essential:
	
	
	\begin{enumerate}
		\item A high-quality and large-scale dataset that can be used to train and evaluate the solution;
		\item An efficient way to check the runtime and debug the model locally without any constraints;
	\end{enumerate}
	
	This challenge addresses the above issues. Real training data, tools, and runtime evaluation options provided to the challenge participants are described in the next sections.
	
	\subsection{Dataset}
	
	In this challenge, we use the REDS~\cite{nah2019ntire} dataset that serves as a benchmark for traditional video super-resolution task as it contains a large diversity of content and dynamic scenes. Following the standard procedure, we use 240 videos for training, 30 videos for validation, and 30 videos for testing. Each video has sequences of length 100, where every sequence contains video frames of 1280$\times$720 resolution at 24 fps. To generate low-resolution data, the videos were bicubically downsampled with a factor of 4. The low-resolution video data is then considered as input, and the high-resolution~--- are the target.
	
	\subsection{Local Runtime Evaluation}
	
	When developing AI solutions for mobile devices, it is vital to be able to test the designed models and debug all emerging issues locally on available devices. For this, the participants were provided with the \textit{AI Benchmark} application~\cite{ignatov2018ai,ignatov2019ai} that allows to load any custom TensorFlow Lite model and run it on any Android device with all supported acceleration options. This tool contains the latest versions of the \textit{Qualcomm QNN, MediaTek Neuron, Hexagon NN, TFLite GPU, Android NNAPI, Samsung ENN, Amlogic AML} and \textit{Arm NN} delegates, therefore supporting all current mobile platforms and providing the users with the ability to execute neural networks on smartphone NPUs, APUs, DSPs, GPUs and CPUs.
	
	\smallskip
	
	To load and run a custom TensorFlow Lite (LiteRT) model, one needs to follow the next steps:
	
	\begin{enumerate}
		\setlength\itemsep{0mm}
		\item Download AI Benchmark from the official website\footnote{\url{https://ai-benchmark.com/download}} or from Google Play\footnote{\url{https://play.google.com/store/apps/details?id=org.benchmark.demo}} and run its standard tests.
		\item After the end of the tests, enter the \textit{PRO Mode} and select the \textit{Custom Model} tab there.
		\item Put the exported TFLite (LiteRT) model into the \textit{Download} folder of the device.
		\item Select mode type \textit{(INT8, FP16, or FP32)}, the desired acceleration / inference options and run the model.
	\end{enumerate}
	
	\noindent These steps are also illustrated in Fig.~\ref{fig:ai_benchmark_custom}. The instructions on how to generate TFLite model from PyTorch, TensorFlow and Keras pre-trained models were provided in the MAI Workshop GitHub repository~\footnote{\url{https://github.com/aiff22/MAI-2025-Workshop}}.
	
	\subsection{Runtime Evaluation on the Target Platform}
	
	In this challenge, we use two flagship mobile SoCs as our target evaluation platforms: \textit{Qualcomm Snapdragon 8 Elite Gen 5} and \textit{MediaTek Dimensity 9500} chipsets with the \textit{Adreno 840} and \textit{Arm Mali G1-Ultra MC12} GPUs, respectively, that can be found in numerous flagship smartphones. The models were parsed and accelerated using the TFLite GPU delegate~\cite{lee2019device} that demonstrated the best runtime results on both platforms. NPU runtimes provided for reference were obtained by running the models with the Qualcomm QNN and MediaTek Neuron TFLite delegates on the Snapdragon 8 Elite Gen 5 and the Dimensity 9500 SoCs. All final solutions were tested using the aforementioned AI Benchmark application.
	
	\begin{table*}[t!]
		\centering
		\resizebox{\linewidth}{!}
		{
			\begin{tabular}{l|c|cc|cc|ccccc|c}
				\hline
				Team \, & \, Author \, & \, Framework \, & \, Model Size, \, & \, PSNR$\uparrow$ \, & \, SSIM$\uparrow$ \, & \multicolumn{2}{c}{\, Snapdragon 8 Elite Gen 5\,} & \multicolumn{2}{c}{\, Dimensity 9500\,} & Avg. GPU & \, Final Score \\
				& & & \small{KB} & & & \, \small{GPU, ms $\downarrow$} \, & \, \small{NPU, ms $\downarrow$} \, &\, \small{GPU, ms $\downarrow$} \, & \, \small{NPU, ms $\downarrow$} \, &  \small{Runtime, ms $\downarrow$} & \\
				\hline
				\hline
ZTE\_cv & try\_one\_try & PyTorch / Keras & 374 & 28.57 & 0.819 & 99.2 & 130 & 148 & \small{Failed} & 121 & 11.38 \\
ZX VIP & SiegeLion & PyTorch / Keras & 63.6 & 28.12 & 0.8057 & 89 & 69.5 & 47.7 & 43.6 & 65 & 11.36 \\
tryagain & tryagain & PyTorch / Keras & 49.6 & 27.55 & 0.7901 & 83.6 & 68.9 & 43.2 & 41.1 & 60 & 5.58 \\
BVISR & Steng & PyTorch & 370 & 26.59 & 0.7532 & 770 & \small{Failed} & 1093 & \small{Failed} & 917 & 0.1 \\
				\hline
Bicubic Upscaling \, & Baseline &  &  & 26.50 & 0.7508 & & & & & & \\
				\hline
			\end{tabular}
		}
		\vspace{2.6mm}
		\caption{\small{Mobile AI 2026 Real-Time Video Super-Resolution challenge results and final rankings. During the runtime measurements, the models were upscaling 10 subsequent video frames from 180$\times$320 to 1280$\times$720 pixels on the Snapdragon 8 Elite Gen 5 and Dimensity 9500 SoCs. Teams \textit{ZTE\_cv} and \textit{ZX VIP} are the challenge winner.}}
		\label{tab:results}
	\end{table*}
	
	\subsection{Challenge Phases}
	
	The challenge consisted of the following phases:
	
	\vspace{-0.8mm}
	\begin{enumerate}
		\item[I.] \textit{Development:} the participants get access to the data and AI Benchmark app, and are able to train the models and evaluate their runtime locally;
		\item[II.] \textit{Validation:} the participants can upload their models to the remote server to check the fidelity scores on the validation dataset, and to compare their results on the validation leaderboard;
		\item[III.] \textit{Testing:} the participants submit their final results, codes, TensorFlow Lite models, and factsheets.
	\end{enumerate}
	\vspace{-0.8mm}
	
	\subsection{Scoring System}
	
	All solutions were evaluated using the following metrics:
	
	\begin{itemize}
		\setlength\itemsep{-0.2mm}
		\item Peak Signal-to-Noise Ratio (PSNR) measuring fidelity score,
		\item Structural Similarity Index Measure (SSIM), a proxy for perceptual score,
		\item The runtime on the target Snapdragon 8 Elite Gen 5 and Dimensity 9500 GPU.
	\end{itemize}
	
	The score of each final submission was evaluated based on the next formula ($C$ is a constant normalization factor):
	
	\smallskip
	\begin{equation*}
		\text{Final Score} \,=\, \frac{2^{2 \cdot \text{PSNR}}}{C \cdot \text{runtime}},
	\end{equation*}
	\smallskip
	
	During the final challenge phase, the participants did not have access to the test dataset. Instead, they had to submit their final TensorFlow Lite models that were subsequently used by the challenge organizers to check both the runtime and the fidelity results of each submission under identical conditions. This approach solved all the issues related to model overfitting, reproducibility of the results, and consistency of the obtained runtime / accuracy values.
	
	\section{Challenge Results}
	
	In this challenge, 4 teams entered the final phase and submitted their results, TFLite models, codes, executables and factsheets. Table~\ref{tab:results} summarizes the final challenge results for both tracks and report PSNR, SSIM and runtime numbers for the valid solutions on the final test dataset and on the target evaluation platform. The proposed methods are described in section~\ref{sec:solutions}, and the team members and affiliations are listed in Appendix~\ref{sec:apd:team}.
	
	\section{Challenge Methods}
	\label{sec:solutions}
	
	\noindent This section describes solutions submitted by top teams participating in the final stage of the MAI 2026 Video Super-Resolution challenge.
	
	\subsection{ZTE\_cv}
	
	\begin{figure}[h!]
	\centering
	\setlength{\tabcolsep}{1pt}
	\resizebox{1.0\linewidth}{!}
	{
		\includegraphics[width=1.0\linewidth]{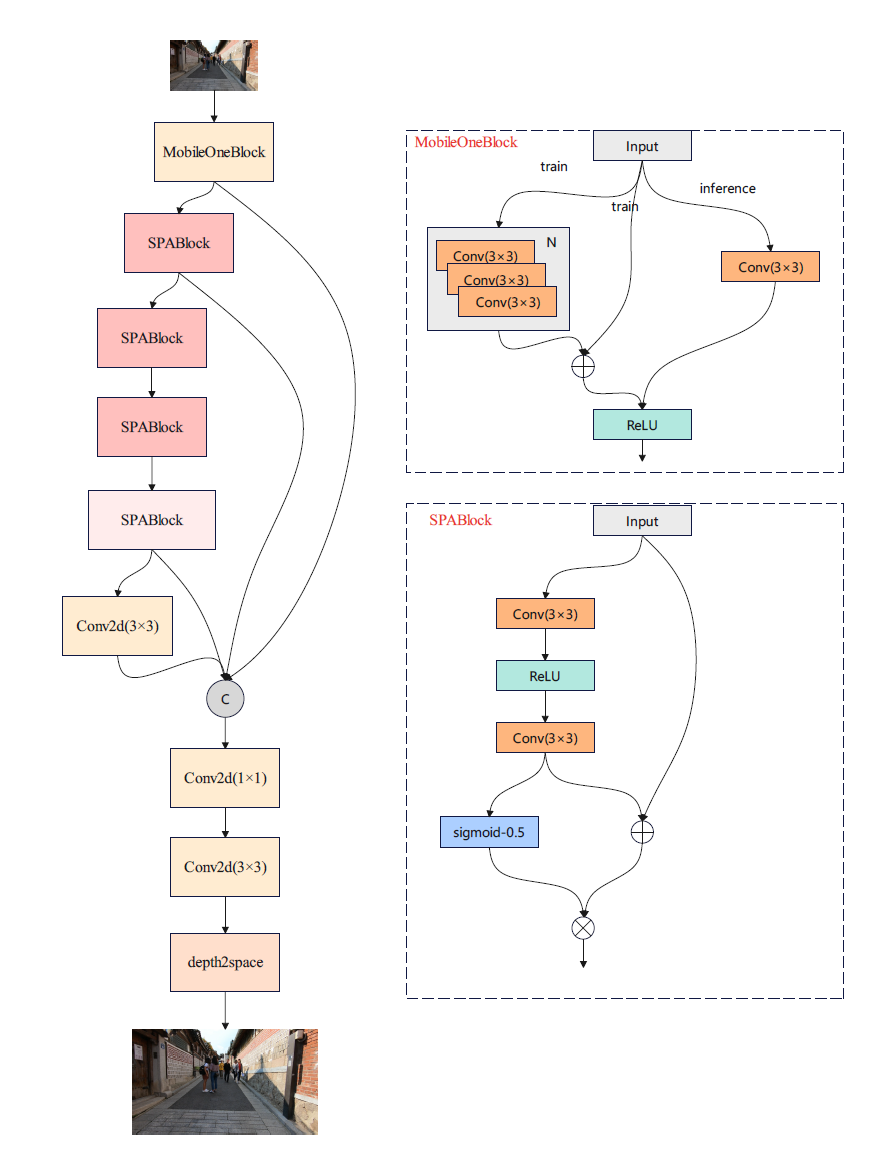}
		}
	\vspace{0.2cm}
	\caption{Network architecture proposed by team ZTE\_cv}
	\label{fig:ZTE_CV}
	\end{figure}
	
	Team ZTE\_cv propose a lightweight frame-wise reconstruction network for real-time video super-resolution, specifically designed to balance restoration fidelity, computational efficiency, and deployment practicality. As illustrated in Fig.~\ref{fig:ZTE_CV}, the proposed framework builds upon a hierarchical feature extraction and fusion paradigm that progressively refines spatial representations under strict efficiency constraints.	The overall design is centered on three complementary principles: re-parameterizable shallow feature modeling for efficient deployment, bounded residual refinement for stable deep feature propagation, and compact multi-level feature aggregation for effective reconstruction. By jointly optimizing architectural simplicity and representational capability, the proposed method achieves high-quality video frame restoration
	while remaining well suited for real-time inference scenarios.
	
	\textBF{Model architecture description.} The proposed network follows a hierarchical reconstruction pipeline consisting of shallow feature extraction, cascaded backbone refinement, multi-level feature fusion, and lightweight upsampling, as shown in Fig.~\ref{fig:ZTE_CV}. At the input stage, a \textit{MobileOneBlock} is employed to extract shallow features. During training, this module adopts a multi-branch convolutional topology to enrich local structural and textural modeling capacity; during inference, all branches are analytically re-parameterized into a single convolution, thereby eliminating redundant memory access and achieving deployment efficiency without introducing additional latency. This design enables stronger representation learning during optimization while preserving a compact execution graph at test
	time. The backbone is composed of multiple cascaded \textit{SPABlocks}, which serve as the principal feature refinement units. Each \textit{SPABlock} applies lightweight residual convolution followed by a shifted sigmoid activation, i.e., Sigmoid(x)-0.5, to explicitly constrain the output range to [-0.5, 0.5]. Such bounded activation effectively suppresses abnormal high-frequency responses in deep feature transformation, mitigates activation drift, and improves training stability in lightweight settings. To further control computational complexity, the last \textit{SPABlock} adopts a channel-halving design, which reduces the computational and memory costs of subsequent processing stages while
	maintaining sufficient representational expressiveness. To fully exploit hierarchical information, the feature fusion stage aggregates shallow features together with refined features from \textit{SPABlocks} at different depths through channel-wise concatenation. This multi-level fusion strategy enables unified integration of low-level textures, intermediate structures, and deeper reconstruction cues. The concatenated features
	are first compressed and aligned by a 1 × 1 convolution, then projected by a 3 × 3 convolution for channel expansion and further refinement. Finally, a \textit{Depth-to-Space} operator is adopted for lightweight upsampling, efficiently rearranging channel-domain representations into the spatial domain. Compared with heavier deconvolution-based alternatives, this design offers a favorable trade-off between reconstruction quality, structural
	simplicity, and hardware-friendly deployment.
	
	\textBF{Target loss functions.} The optimization objective is designed in a progressive manner to match the learning demands of different training stages. In the initial stage, the network is supervised with the $L_1$ loss, which provides robust and stable gradient signals for establishing fundamental reconstruction capability. This stage mainly encourages faithful recovery of coarse structures and basic textural content, while facilitating stable convergence of the lightweight model. In the final fine-tuning stage, the training objective is switched from $L_1$ loss to Mean Squared Error (MSE) loss. Owing to its stronger sensitivity to larger reconstruction deviations, MSE imposes greater penalties on residual errors in fine structures and high-frequency details, thereby improving optimization toward distortion-oriented metrics. This staged loss transition, from robust pixel-level fitting to detail-sensitive refinement, allows the model to progressively enhance reconstruction precision and achieve stronger performance on objective evaluation metrics such as PSNR.
	
	\textBF{Model training description.} The training pipeline follows a multi-stage progressive optimization strategy tailored for stable convergence and gradual enhancement of reconstruction quality. In the first stage, the model is trained for basic reconstruction using image patches of size 384 × 384, which reduces optimization difficulty and accelerates early convergence. The Adam optimizer is adopted with a batch size of 32 and an initial learning rate of $5 \times 10^{-4}$, while the $L_1$ loss is used as the supervision objective. This stage aims to establish a stable parameter update trajectory and to ensure reliable recovery of fundamental texture information. In the second stage, the patch size is increased to 512 × 512 to enlarge the effective receptive field, thereby improving the model's ability to capture broader contextual dependencies and more complex local structures. This progressive expansion encourages the network to move beyond local texture fitting toward stronger holistic structure modeling. In the third stage, metric-oriented fine-tuning is conducted by reducing the learning rate to $10^{-4}$ and replacing the
	$L_1$ loss with MSE loss. This stage emphasizes the correction of residual reconstruction errors, particularly in high-frequency regions, and further improves distortion-based restoration accuracy. Through this progressive optimization scheme --- from local to global modeling, and from basic fidelity to high-frequency refinement --- the network gradually improves the reconstruction quality of video frames and achieves favorable final performance.
	
	\subsection{ZX VIP}
	
	\begin{figure*}[h!]
		\centering
		\setlength{\tabcolsep}{1pt}
		\resizebox{0.8\linewidth}{!}
		{
			\includegraphics[width=1.0\linewidth]{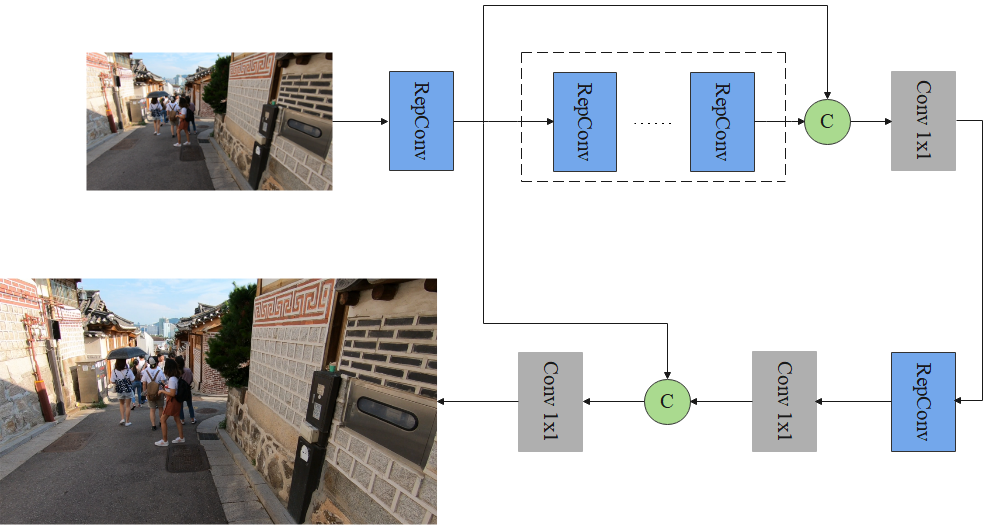}
		}
		\vspace{0.2cm}
		\caption{RepNet-VSR network architecture proposed by team ZTE VIP}
		\label{fig:ZTE_VIP}
	\end{figure*}
	
	The authors employed a two-phase training strategy. During the initial phase, Neural Architecture Search (NAS) was utilized to conduct preliminary parameter optimization regarding channel quantities and the number of reparameterization modules. Subsequently, the authors initialized the model with parameters from the preceding phase and perform fine-tuning using an $L_2$-norm loss function for enhanced performance refinement.
	
	\textBF{Model architecture description.}  Team ZX VIP developed the RepNet-VSR architecture demonstrated in Fig.~\ref{fig:ZTE_VIP}. The authors employed channel concatenation to integrate multi-scale features from deep and shallow network layers, thereby enhancing the model's hierarchical feature representation capabilities. To optimize computational efficiency, the authors incorporated 1×1 convolutional layers for dimensionality reduction throughout the fusion process. Specifically, prior to the depth-to-space operation, the authors substituted conventional 3×3 convolutions with 1×1 convolutions to achieve efficient channel compression from 48 to 3 dimensions. This architectural modification enables accelerated 4× upsampling while maintaining spatial information integrity. The following methods were additionally adopted:
	
	\begin{itemize}
	\item NAS search to search for the best parameter configuration between PSNR and FLOPs.
	\item 1×1 convolutional layers for dimensionality reduction, enhancing computational efficiency while preserving feature representation
	capabilities.
	\item Multi-level feature fusion via channel concatenation enhances representational capacity by combining low-level textures and high-level semantics.
	\item Network capability was additionally enhanced through structural reparameterization, decoupling training-time parameterization from inference-time architecture to optimize both representational capacity and computational efficiency.
	\end{itemize}
	
	\textBF{Model training description.} The models were trained using PyTorch Lightning with mixed precision (FP16) along with the Adam optimizer configured with $\beta_1 = 0.9$ and $\beta_2 = 0.999$. A starting learning rate of $5 \times 10^{-4}$ was employed. A decaying learning rate scheduler is implemented across all stages, featuring a 500-epoch warm-up period followed by linear decay until the learning rate reaches $10^{-8}$. HR patches with dimensions 384$\times$384 were randomly extracted from high-resolution images and corresponding LR patches of size 96$\times$96 from low-resolution images. The training process consists of two distinct phases. During the initial phase, Neural Architecture Search (NAS) is employed to conduct architectural exploration, optimizing both channel quantities and the count of re-parameterizable modules. The objective function guides this optimization to maintain an optimal equilibrium between image restoration quality (PSNR) and computational efficiency. In the subsequent refinement phase, the optimal configuration identified in the first stage is preserved, with the pretrained model undergoing precision adjustment using $L_2$ Loss fine-tuning. All hyperparameters remain consistent across both stages to ensure training continuity, with the second phase focusing exclusively on parameter optimization within the established architectural framework.

	\section{Additional Literature}
	
	An overview of the past challenges on mobile-related tasks together with the proposed solutions can be found in the following papers:
	
	\begin{itemize}
		\item Image Super-Resolution:\, \cite{ignatov2018pirm,cai2019ntire,timofte2018ntire,lugmayr2020ntire}
		\item Learned End-to-End ISP:\, \cite{ignatov2019aim,ignatov2020aim,wirzberger2022lan,ignatov2022microisp,ignatov2022pynetv2}
		\item RGB Image Enhancement:\, \cite{ignatov2018pirm,ignatov2019ntire,ignatov2017dslr,ignatov2018wespe}
		\item Bokeh Effect Rendering:\, \cite{ignatov2019aimBokeh,ignatov2020aimBokeh,ignatov2020rendering}
		\item Image Denoising:\, \cite{abdelhamed2019ntire,abdelhamed2020ntire,flepp2024real}
	\end{itemize}
	
	\section*{Acknowledgements}
	
	We thank AI Witchlabs, ETH Z\"urich, and the University of W\"urzburg (Computer Vision Lab), the organizers and sponsors of this Mobile AI 2026 challenge.
	
	\appendix
	\section{Teams and Affiliations}
	\label{sec:apd:team}
	
	\bigskip
	
	\subsection*{Mobile AI 2026 Team}
	\noindent\textit{\textbf{Title: }}\\ Mobile AI 2026 Real-Time Video Super-Resolution Challenge\\
	\noindent\textit{\textbf{Members:}}\\ Andrey Ignatov$^{1,3}$ \textit{(andrey@vision.ee.ethz.ch)}, Georgy Perevozchikov$^2$ \textit{(georgii.perevozchikov@uni-wuerzburg. de)}, Radu Timofte$^{2,3}$ \textit{(radu.timofte@uni-wuerzburg.de)}\\
	\noindent\textit{\textbf{Affiliations: }}\\
	$^1$ Computer Vision Lab, ETH Zurich, Switzerland\\
	$^2$ Computer Vision Lab, University of W\"urzburg, Germany\\
	$^3$ AI Witchlabs, Switzerland\\
	
	\subsection*{ZTE\_cv}
	\noindent\textit{\textbf{Title:}}\\ RepHier-VSR: Reparameterized Hierarchical Network for Real-Time Video Super-Resolution \\
	\noindent\textit{\textbf{Members: }}\\ Kailing Tang \textit{(tang.kailing@zte.com.cn)}, Liwen Zhang, Zhe Xu, Zhipei Lei, Minjian Zhang, Dingyong Gou, Yanlin Wu, Cong Li, Xiaohui Cui\\
	\noindent\textit{\textbf{Affiliations: }}\\
	ZTE Corporation\\
	
		\subsection*{ZX VIP}
	\noindent\textit{\textbf{Title:}}\\ RepNet-VSR for Efficient Video Super-Resolution \\
	\noindent\textit{\textbf{Members: }}\\ Diankai Zhang \textit{(zhang.diankai@zte.com.cn)}, Biao Wu, Shaoli Liu, Si Gao, Chengjian Zheng, Ning Wang\\
	\noindent\textit{\textbf{Affiliations: }}\\
	Central R\&D Institute, ZTE Corporation\\
	
	\subsection*{BVISR}
	\noindent\textit{\textbf{Title:}}\\ A lightweight CNN Architecture combined with Multi-teacher Knowledge Distillation (MTKD), \\
	\noindent\textit{\textbf{Members: }}\\ Siyue Teng \textit{(eq21135@bristol.ac.uk)}, Yuxuan Jiang, Fan Zhang, David Bull\\
	\noindent\textit{\textbf{Affiliations: }}\\
	University of Bristol, England\\
	
	{\small
		\bibliographystyle{ieeenat_fullname}
		\bibliography{egbib}
	}
	
\end{document}